\documentclass[11pt]{article}
\usepackage[preprint]{acl}
\usepackage{times}
\usepackage{latexsym}
\usepackage[T1]{fontenc}
\usepackage[utf8]{inputenc}
\usepackage[russian,english]{babel}
\usepackage{microtype}
\usepackage{inconsolata}
\usepackage{graphicx}
\usepackage{booktabs}
\usepackage{multirow}
\usepackage{textcomp}
\usepackage{dirtytalk}
\usepackage{enumitem}
\usepackage{todonotes}
\usepackage{subcaption}
\newcommand{\tok}[1]{\textquotesingle#1\textquotesingle}
\usepackage{booktabs,amssymb,xcolor}
\newcommand{\multiple}[1]{\textcolor{gray}{#1}}
\usepackage[most]{tcolorbox}  \usepackage{xcolor}
\definecolor{tfblue}{HTML}{2A78D6}
\definecolor{tfgrey}{HTML}{52514E}
\definecolor{tfgrey}{gray}{0.45}
\providecommand{\lang}[1]{{\scriptsize\textcolor{tfgrey}{\textsc{#1}}}}
\providecommand{\langs}[1]{\lang{#1}}

\title{True Friends: Cross-Lingual Alignment for Similar Words in \\ Subword, Character-Based and PIXEL Models}

\author{
  Jenny Kunz
  \\
  Department of Computer and Information Science
  \\
  Linköping University
  \\
  \texttt{jenny.kunz@liu.se}
}

\begin{document}
\maketitle
\begin{abstract}
Subword tokenizers often split closely related word forms into entirely different tokens. This has motivated the development of alternative input representations such as characters or visually rendered text. 
We study how the input representations affect the alignment of words with high surface similarity across languages, both within a script and across the Latin and Cyrillic scripts.
To this end, we build a dataset of \textit{true friends}: word pairs with similar form and shared meaning across related languages, covering 21 Slavic and Germanic languages in Latin and Cyrillic script. 
We use it in ABX-style meaning-discrimination probes on matched models that differ only in their input representation, 
probing isolated words, words in context, full sentences, and isolated letters across scripts. 
We find that character and PIXEL models align isolated true friends almost perfectly, whereas the subword model is not as aligned, especially across scripts. 
In context and at the sentence level, however, the differences largely disappear. 
At the level of single letters, character and subword models learn Latin--Cyrillic correspondences without shared input units. PIXEL models confuse 
letters that look alike but have different sounds in a standalone setup, but this is resolved when the script is clear from the context.\footnote{We release our models in a HuggingFace collection: \url{https://huggingface.co/collections/jekunz/true-friends}. Code and data are available on GitHub: \url{https://github.com/jekunz/true-friends}.}

\end{abstract}

\section{Introduction}

A \textit{false friend} is a word that looks the same or similar in two languages but means something different, such as the classical example of English \textit{gift} and German \textit{Gift} (`poison'). 
Its counterpart, the \textit{true friend}, looks similar \emph{and} means the same thing in both languages. True friends are often cognates: words that descend from a common ancestor and have kept both their form and their meaning. 

\begin{figure}[t]
\centering
\begin{tcolorbox}[enhanced, width=\columnwidth, colback=white, colframe=tfblue!70,
    boxrule=0.6pt, arc=2mm, left=6pt, right=6pt, top=4pt, bottom=4pt,
    title={\footnotesize\bfseries `water' in the Slavic languages}, coltitle=white,
    colbacktitle=tfblue!80, fonttitle=\sffamily]
\small
\renewcommand{\arraystretch}{1.35}
\begin{tabular}{@{}l@{\hspace{5pt}}l@{\hspace{8pt}}l@{\hspace{8pt}}l@{}}
 & & {\scriptsize\textcolor{gray}{XLM-R}} & {\scriptsize\textcolor{gray}{PIXEL}} \\
\foreignlanguage{russian}{\textit{вода}} & \langs{ru uk bg mk sr} & \texttt{[\tok{\_\foreignlanguage{russian}{вода}}]} & \raisebox{-0.3\height}{\includegraphics[height=1.15em]{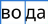}} \\
\foreignlanguage{russian}{\textit{вада}} & \langs{be}             & \texttt{[\tok{\_\foreignlanguage{russian}{в}}, \tok{\foreignlanguage{russian}{ада}}]} & \raisebox{-0.3\height}{\includegraphics[height=1.15em]{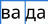}} \\
\textit{woda} & \langs{pl}             & \texttt{[\tok{\_wo}, \tok{da}]} & \raisebox{-0.3\height}{\includegraphics[height=1.15em]{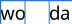}} \\
\textit{voda} & \langs{cs sk sl hr bs} & \texttt{[\tok{\_voda}]} & \raisebox{-0.3\height}{\includegraphics[height=1.15em]{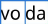}} \\
\end{tabular}
\end{tcolorbox}
\caption{The word for `water' in the Slavic pretraining languages, its XLM-RoBERTa tokenization, and its rendering for PIXEL-M4 (blue lines: patch boundaries).}
\label{fig:water}
\end{figure}

The word for `water' is a good illustration. In the Germanic languages we find \textit{water} (English, Dutch, Afrikaans), \textit{Wasser} (German), \textit{vatten} (Swedish), \textit{vatn} (Icelandic, Faroese), \textit{vann} (Norwegian Bokmål), and \textit{vand} (Danish). In the Slavic languages we find \foreignlanguage{russian}{\textit{вода}} (\textit{voda}; Russian, Ukrainian, Bulgarian, Macedonian, Serbian), \foreignlanguage{russian}{\textit{вада}} (\textit{vada}; Belarusian), \textit{woda} (Polish), and \textit{voda} (Czech, Slovak, Slovene, Croatian, Bosnian). All of these go back to one Proto-Indo-European root. 

For a human reader, such similarities are an obvious aid to understanding related languages. For a language model, however, they may be invisible. Subword tokenization can split near-identical words into completely different token sequences. The tokenizer of the XLM-RoBERTa model \citep{conneau-etal-2020-unsupervised}, for example, segments the Slavic words for `water' as in Figure~\ref{fig:water}, where we see high character overlap within scripts, and a certain visual similarity across scripts\footnote{The Latin and the Cyrillic scripts have a common ancestor, the Greek alphabet, which gives them a relatively high surface similarity. As the Latin script does not have letters for some sounds in Slavic languages, Latin-script Slavic languages use diacritics (e.g., the Czech háček in \textit{č}) or digraphs (such as Polish \textit{sz}) \citep{corbett1993slavonic}. Therefore, there is high visual similarity both within and across scripts in the Slavic languages, but often little token overlap.}, but no token overlap. This may hinder cross-lingual transfer, reduce training efficiency, and contribute to the curse of multilinguality \citep{conneau-etal-2020-unsupervised}. 

Alternative input representations can make this overlap available to the model. Character-based models have high token overlap between related words written in the same script \citep{edman-etal-2024-character}, but none across scripts. PIXEL-based models, which process text as rendered images \citep{rust2023language}, may additionally capture cross-script similarity: Latin and Cyrillic share many visually similar letters, and in many cases also the same or similar letter--sound correspondences. 

We study these differences with models of the same size, trained on the same data, that differ only in their input: subword tokens, characters, or rendered texts, following these questions: 
\begin{enumerate}[label=RQ\arabic*, leftmargin=2.5em, itemsep=0pt, topsep=1pt]
    \item \label{rq:word_alignment_isolation} Are similar words more aligned in models that have finer-grained access to the words' surface form (i.e., character-based and PIXEL models)?
    \item \label{rq:word_alignment_context} Does the potentially improved alignment of isolated words carry over when words stand in a sentence context? 
    \item \label{rq:word_alignment_script} Are PIXEL models better at aligning words across the Latin and Cyrillic scripts? 
    \item \label{rq:character_alignment_script} Do character- and subword-based models learn the mapping between the two scripts despite having no shared input units? 
\end{enumerate}
To answer these questions, we construct a dataset of true-friend pairs and use it in ABX meaning-discrimination probes \citep{de-seyssel-etal-2025-discriminating}, which test whether a model's representation of a word is closer to its true friend than to a distractor. 

We find (\ref{rq:word_alignment_isolation}) that PIXEL models and especially character-based models do align true friends better than the subword models. However (\ref{rq:word_alignment_context}), the subword model's weakness on isolated words \textit{almost} disappears in context and at the sentence level, where all models perform similarly. 

We find (\ref{rq:word_alignment_script}) that PIXEL models align isolated words across scripts far better than the subword model, but not better than the character model. This can be explained by the fact (\ref{rq:character_alignment_script}) that the character model, even without shared input units, learns a near-complete Latin--Cyrillic transliteration table, and the subword model a largely correct one. In addition, the PIXEL models' visual input is a mixed blessing: in isolation they confuse letters that look alike but sound different, such as \foreignlanguage{russian}{р} (sounds like \textit{r}) and \textit{p}, but resolve almost all such confusions once the surrounding text makes the script clear.

\section{Background}
Cross-lingual representation alignment has been discussed at least since distributional learning has become common in NLP 
\citep{mikolov2013exploitingsimilaritieslanguagesmachine, faruqui-dyer-2014-improving}. 
A natural feature to discuss in the context of cross-lingual alignment is \textbf{vocabulary overlap}. However, 
\citet{conneau-etal-2020-emerging} show that models learn universal latent symmetries across languages in the representation space even without a shared vocabulary. 
Still, romanization of different scripts helps cross-lingual transfer \citep{purkayastha-etal-2023-romanization, jung-etal-2026-happiness, zhang2026formtransferallpretraining} and alignment \citep{liu-etal-2025-transliterations, Cao2020Multilingual}, and \citet{wu-dredze-2019-beto} find that BERT's cross-lingual transfer abilities are strongly correlated with the percentage of overlapping subwords. \citet{k2020crosslingualabilitymultilingualbert} however find that \say{lexical overlap between languages plays a negligible role in the cross-lingual success} of mBERT, and \citet{limisiewicz-etal-2023-tokenization} find that vocabulary overlap can even be detrimental to certain word-level downstream tasks, while sentence-level tasks benefit from it. \citet{kallini-etal-2025-false} find that performance improves as overlap increases, driven mostly by tokens with shared meanings; \citet{brillant2026tokenizingcrosslingualhomographs} propose language cues that encourage the tokenizer to distinguish homographs, to avoid the confusion of \textit{false friends}.
Across scripts, vocabulary overlap is impossible without transliteration, but this does not mean that the representations are generally not aligned \citep{hammerl-etal-2025-beyond}. 

\paragraph{Alternatives to Subword Tokenization}

An obvious alternative to subword tokenization is \textbf{character- or byte-level models}. 
\citet{xue-etal-2022-byt5} show that a byte-level model is more robust to noise and better on tasks that are sensitive to spelling than a subword-based model. 
\citet{edman-etal-2024-character} show that character-based translation models generally lead to higher-quality translations, especially for orthographically similar words and rare words. 
However, such models have not been widely adopted, due to their inefficiency and the fact that their performance is not generally better \citep{libovicky-etal-2022-dont, clark-etal-2022-canine}. 
The latter may be due to character information being decodable even from representations of subword models \citep{kaushal-mahowald-2022-tokens}.

Another alternative is to use \textbf{images of rendered text}, where any script that can be typeset can be represented. 
Building on \citet{salesky-etal-2021-robust}, PIXEL models were introduced by \citet{rust2023language}, who explicitly motivated the design by \say{making it possible to transfer representations across languages based on orthographic similarity or the co-activation of PIXELs.} 
On the representational side, 
\citet{tatariya-etal-2024-pixology} find that the first layers mostly do visual processing, while syntactic and semantic information emerges in higher (and thereby fewer) layers than in BERT, with semantic performance lagging behind BERT. 

While these first works were monolingual, 
\citet{salesky-etal-2023-multilingual} train multilingual PIXEL-based translation models, whose sentence representations cluster by script, whereas those of subword models cluster by language and family. 
\citet{kesen-etal-2025-multilingual} introduce PIXEL-M4, pretrained on English, Hindi, Ukrainian, and Simplified Chinese. The model develops a \say{semantic embedding space closely aligned across the languages used for pretraining}. The alignment is particularly high between English and Ukrainian; we hypothesize that this is a result of shared visual features of the Latin and Cyrillic scripts.
\citet{kesen2026scalingmultilingualpretrainingPIXEL} train PIXEL models with up to 16 languages and, like us, analyze them with ABX probes, finding that semantic alignment emerges with depth and that adding more languages and scripts weakens alignment. 

\section{Experimental Setup}

\subsection{Cross-Lingual Alignment (ABX) setup}

We measure cross-lingual alignment in the models' representation space, testing whether similar meanings across languages result in similar representations. We use the ABX meaning-discrimination probes proposed by \citet{de-seyssel-etal-2025-discriminating} in the following setup.  
Each item is a triplet (X, A, B), where    
\textbf{X} is a word or sentence, 
\textbf{A} is its true friend in a related language (a translation that is also similar in form), and
\textbf{B} is a distractor of the same length and capitalization as A.

Each string is encoded on its own, with the same input format as in pretraining. We then mean-pool the hidden states of each layer.
For the subword and character models, we pool over all positions for the word, or over the full sentence; for PIXEL, we pool over the text patches for the word, or over the full sentence. 
An item is correct if X is closer to A than to B by cosine distance, so chance is 50\%. 

\subsection{Dataset}

\begin{figure}[t]
\centering
\begin{tcolorbox}[enhanced, width=\linewidth, colback=white, colframe=tfblue!70,
    boxrule=0.6pt, arc=2mm, left=6pt, right=6pt, top=5pt, bottom=5pt,
    title={\small\bfseries ABX triplets}, coltitle=white, colbacktitle=tfblue!80,
    fonttitle=\sffamily]
\small
\begin{tabular}{@{}l@{\hspace{8pt}}l@{\hspace{14pt}}l@{}}
 & \textbf{True friends} & \textbf{Control} \\[2pt]
X & Slovenien \lang{swe} & Slovenien \lang{swe} \\
A & Slóveníu \lang{isl} \hfill\textcolor{tfgrey}{\scriptsize true friend} & Sloesien \lang{swe} \hfill\textcolor{tfgrey}{\scriptsize corrupted X} \\
B & Singapúr \lang{isl} \hfill\textcolor{tfgrey}{\scriptsize distractor} & Veirgini \lang{swe} \hfill\textcolor{tfgrey}{\scriptsize corrupted \textit{Virginia}} \\
\end{tabular}

\end{tcolorbox}
\caption{An example triplet from the Germanic set and its corrupted-word control.}
\label{fig:abx-example}
\end{figure}

\paragraph{True-friend pairs} We extract true friends from the multi-way parallel FLORES-200 dataset, which provides translations of the same sentences in all our languages. For each pair of languages and each pair of parallel sentences, we consider content words of at least four characters and match each word to its counterpart with the lowest Levenshtein distance in the other sentence, after stripping diacritics. To obtain cross-script pairs, Cyrillic words are romanized before matching. A pair is kept only if the two words are mutual nearest neighbors and their normalized edit distance lies between 0.08 and 0.45, i.e.\ they are similar but not identical; for cross-script pairs, a distance of 0 after romanization is allowed, since the words then still differ in script. In the example in Figure~\ref{fig:abx-example}, Swedish \textit{Slovenien} and Icelandic \textit{Slóveníu} (`Slovenia') are matched this way, with a normalized edit distance of 0.22.

To reduce the number of wrong matches, we also require the two words to have the same part-of-speech tag in their source sentences, using the Stanza tagger \citep{qi-etal-2020-stanza}. This removes 27.3\% (Slavic, same-script), 36.9\% (Slavic, cross-script) and 31.0\% (Germanic) of the candidate pairs. 

\paragraph{Distractor Choice}

B is a random other word from the dataset that has the same length and capitalization and that has an edit distance > 0.6 after romanization from A, and is not equal to A or X.

\paragraph{Control dataset} A model may recognize true friends purely from their similarity in form. To separate this from shared meaning, we build a control set of the same form in which all words except X are meaningless, so that a model can only rely on surface similarity. For each triplet (X, A, B) in the main set, there is one control triplet, where 
\textbf{X} is the same word as in the main set, 
\textbf{A} is a corrupted copy of X that differs from X by as much as the real true friend did, and 
\textbf{B} is made the same way from a different word of the same language. 

In Figure~\ref{fig:abx-example}, A is \textit{Sloesien}, a corruption of \textit{Slovenien} at the same edit distance as \textit{Slóveníu} (0.22), and B is \textit{Veirgini}, a corruption of \textit{Virginia}. The difference between a model's accuracy on the true friends and on the control estimates how much it gains from shared meaning beyond spelling. 

\paragraph{Words in context} To test whether sentence context changes the picture, we place the words of the main set in their FLORES-200 sentences. Here, 
\textbf{X} appears in its own sentence, 
\textbf{A} appears in the translation of that sentence, from which the pair was originally extracted, and
\textbf{B} is replaced by a different word of A's sentence\footnote{Since X and A are translations of the same sentence, a distractor from a different sentence would let a model favor A through sentence-level similarity alone. Drawing B from A's own sentence gives A and B the same context, so that only the word itself differs.}, with a normalized edit distance to A above 0.6 after romanization and a length as close to A's as possible. 
While the model reads a sentence, we average only the hidden states of the word's own positions in each layer.

\paragraph{Sentences} Finally, we test alignment at the sentence level. X and A are translations of the same FLORES-200 sentence in two related languages, and B is a different FLORES sentence in A's language whose word count is within $\pm$3 of A's, to avoid length as a confounder\footnote{This is because averaging longer sequences lets the sentence representation move closer to a mean representation. }. We sample 200 triplets per language pair, giving 5,200 Slavic triplets (1,600 of them cross-script) and 4,000 Germanic triplets. Each sentence is encoded on its own and mean-pooled over all positions, as for isolated words. Every pair is also annotated with its \textbf{cognate density}, the share of content words in X that have a true friend in A, which allows relating sentence-level accuracy to how much word-level form overlap the two sentences share.

\begin{figure*}
    \centering
    \captionsetup[subfigure]{skip=2pt}
    \begin{subfigure}{0.49\textwidth}
        \includegraphics[width=\linewidth]{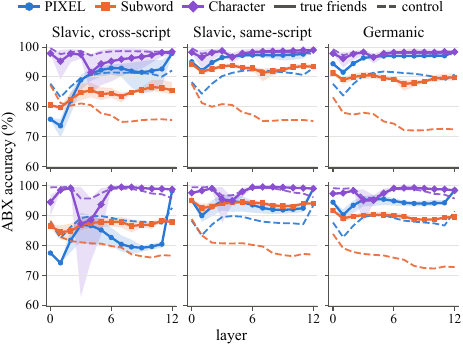}
        \caption{Isolated words vs.\ corrupted word control.}
        \label{fig:word_layers_isolated}
    \end{subfigure}\hfill
    \begin{subfigure}{0.49\textwidth}
        \includegraphics[width=\linewidth]{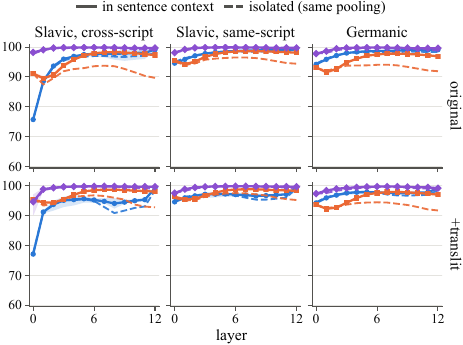}
        \caption{Words in sentence context vs.\ isolated words.}
        \label{fig:word_layers_context}
    \end{subfigure}
    \caption{Word-level ABX results over layers.  }
    \label{fig:word_layers}
\end{figure*}

\subsection{Models}

To isolate the effect of the input representation, we train three models that differ only in how text is presented to them, and are matched in architecture size, training data, and objective. 
Our \textbf{PIXEL} models render text with the adaptive renderer by \citet{kesen2026scalingmultilingualpretrainingPIXEL}, with $16\times16$ PIXEL patches rendered as character bigrams.
Our \textbf{subword} models use a BPE vocabulary of 64k tokens, shared across all languages and trained on the pretraining data.
Our \textbf{character} models use one token per Unicode character, with a vocabulary of the 3,023 characters that occur at least 100 times in the pretraining data.

The subword and character models follow the ModernBERT encoder architecture \citep{warner-etal-2025-smarter}; PIXEL uses \citet{kesen2026scalingmultilingualpretrainingPIXEL}'s encoder, a vision-transformer encoder over image patches (which is similar in architecture to ModernBERT). All three encoders have 768 hidden units, 12 layers and 12 attention heads, use rotary position embeddings and full attention in every layer, and are trained with masked-input reconstruction on 25\% of the input: PIXEL reconstructs masked spans of 1--6 patches, the character model masked spans of 2--12 characters (the same distribution in characters), and the subword model 25\% of the tokens. 

\paragraph{Training data} The models are trained on FineWeb2 \citep{penedo2025fineweb} in 21 languages: 6 Slavic languages in Cyrillic script (rus, ukr, bel, bul, mkd, srp), 6 Slavic languages in Latin script (pol, ces, slk, hrv, slv, bos), and 9 Germanic languages (eng, deu, nld, afr, ltz, swe, dan, nob, isl).
Documents are split into chunks of at most 512 PIXEL patches, and every model sees the same chunks: 1.22M per language and 25.6M in total.

\paragraph{Data setups} Each model is trained in two setups:
\textit{original}, where all text is in its original script, and 
\textit{+translit}, which is as \textit{original}, but 10\% of the Cyrillic documents are replaced by parallel chunks, in which each passage is followed by its transliteration into Latin script. 
The parallel chunks give the models explicit exposure to the correspondence between the two scripts, inspired by findings that parallel data helps cross-lingual transfer \citep{NEURIPS2019_c04c19c2, reid-artetxe-2023-role, shen-etal-2025-unaligned} and increases alignment \citep{Cao2020Multilingual, liu-etal-2025-transliterations}. 

To estimate the variance between runs, we train each model and setup with three random seeds. 

\section{Results}

\subsection{Isolated Words}

Figure~\ref{fig:word_layers_isolated} shows ABX accuracy per layer for true friends and the corrupted-word control. At the last layer, PIXEL and the character model recognize true friends almost perfectly in all subsets, including cross-script pairs. The subword model clearly has a lower alignment, especially across scripts. 

The character model starts off near its maximum at the input layer; its input units already align the two scripts letter by letter, and the deeper layers add little. 
PIXEL starts lowest across scripts, and builds the alignment over the layers, peaking at the last layer. Parallel data (\textit{+translit}) changes the final accuracies little, but delays PIXEL's cross-script alignment to the top layers. 

\paragraph{Control} The character model scores almost as high on corrupted copies of a word as on its true friend, so it is likely that its accuracy reflects mostly surface similarity. PIXEL scores 6--7 points higher on true friends than on the control, and the subword model 15--17 points, as its control accuracy is low (75--77). The latter may however be because the tokenization for the corrupted words is more fragmented compared to actually existing words. 

\begin{figure*}
    \centering
    \includegraphics[width=0.49\textwidth]{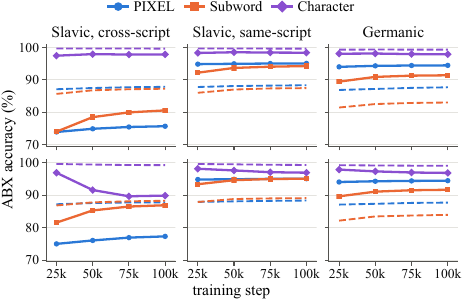}\hfill
    \includegraphics[width=0.49\textwidth]{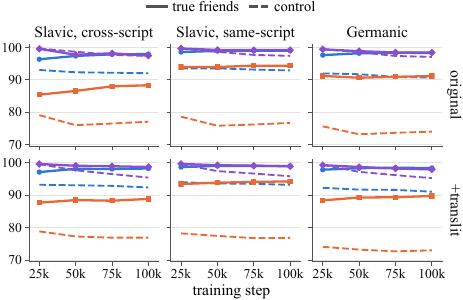}
    \caption{Word-level ABX results over training, at the first layer (left) and the last layer (right).}
    \label{fig:word_training}
\end{figure*}

Looking at the learning trajectory (Figure~\ref{fig:word_training}), 
we see that at layer 0, PIXEL barely changes, as its input is a fixed rendering of the text, while the subword model's token embeddings become steadily more aligned across scripts. The character model's layer 0 is aligned from the first checkpoint on (97--98); with \textit{+translit}, it decreases (97$\rightarrow$90). 

\begin{figure}
    \centering
    \includegraphics[width=\linewidth]{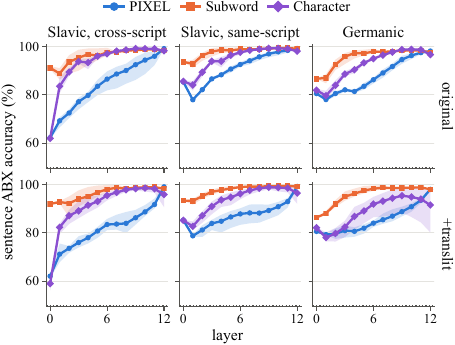}
    \caption{Sentence-level ABX results, over layers. }
    \label{fig:sentence_layers}
\end{figure}

At the last layer, all models are close to their final accuracy after 25k steps; PIXEL still improves slightly (96$\rightarrow$98), while the subword model's cross-script accuracy stays at 85--89 throughout. Training longer is therefore unlikely to close the gap between the subword model and the other models. 

\subsection{Words in Context} Figure~\ref{fig:word_layers_context} compares the words of the default set inside their FLORES sentences with the same words in isolation\footnote{To isolate the effect of the context, both conditions pool only over the word's own positions (its tokens, characters or patches); this is why the isolated baseline differs slightly from Figure~\ref{fig:word_layers_isolated}, where special tokens are included in the pooling.}. 
Context helps the subword model most: its last-layer accuracy on Slavic cross-script pairs rises from 89.7 in isolation to 97.3 in context (\textit{original}; same-script: 94.4$\rightarrow$98.1, Germanic: 91.9$\rightarrow$96.9). This brings it close to PIXEL and the character model, which are already at 98--99 in isolation and reach 99--100 in context. (At the input layer, where there is no context yet, the isolated and in-context results are obviously the same.)

\subsection{Sentence-Level Results}

At the sentence level (Figure~\ref{fig:sentence_layers}), all three models reach 96--99 at the last layer. The subword model's weakness on single words thus disappears once whole sentences are compared. The models reach this point at different depths: the subword model is near its maximum by the middle layers, PIXEL rises steadily and peaks only at the last layer, and the character model peaks around layers 9--10 and drops slightly at the end. 

\begin{figure}
    \centering
    \includegraphics[width=\linewidth]{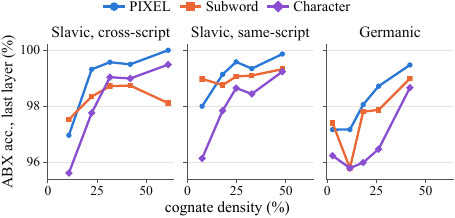}
    \caption{Sentence-level ABX results, plotted against cognate density (percentage of true friends).}
    \label{fig:sentence_density}
\end{figure}

Figure~\ref{fig:sentence_density} relates sentence-level accuracy to cognate density, the share of words in X that have a true friend in A. For all three models, accuracy is close to ceiling at all densities, but consistently rises by 1--3 points from the lowest to the highest bin. So, while shared surface forms are not crucial for alignment, they do provide some benefit.

\section{Further Analysis}

\subsection{Character Alignment}
\label{sec:char_alignment}

To test whether the models align the two scripts at the level of single letters, we perform a retrieval task: each of the 32 Cyrillic letters that have a one-letter correspondence in Latin script 
is a query, the Latin letters are the candidates, and we report retrieval@1, i.e.\ how many Cyrillic letters have their transliteration as the nearest Latin letter. In each layer, all letter vectors are mean-centered by script and compared by cosine. We test two conditions: (1) 
\textit{Isolated letters}, where each letter is on its own\footnote{For PIXEL, it is rendered into its own patch; for the subword and character models, we use its token. } and (2) \textit{Letters in context}, where each letter is inserted as a one-letter word into ten FLORES sentences of each Cyrillic-script language that contains it, and its transliteration into the same sentences transliterated to Latin. 
As a one-letter word is a rendering unit of its own, the letter still occupies a single PIXEL patch; its representation is taken at that position and averaged over the sentences. 

\begin{figure}
    \centering
    \includegraphics[width=\linewidth]{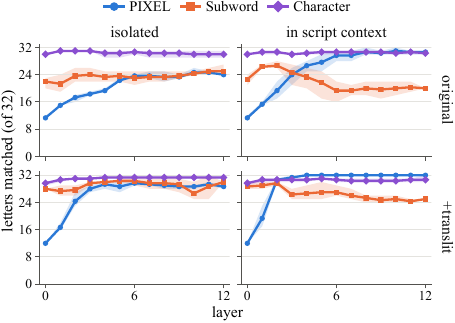}
    \caption{Script alignment on character basis: retrieval@1 of the transliteration among the Latin letters.}
    \label{fig:character_layers}
\end{figure}

\paragraph{Findings} Figure~\ref{fig:character_layers} shows that the character model has a near-complete transliteration table from the input layer on: 30 of 32 letters at layer 0 and 30--31 at the last layer. Its misses are \foreignlanguage{russian}{ґ}, which occurs only in Ukrainian and is rare in training, and \foreignlanguage{russian}{э}.

The subword model starts lower: 22 (original) and 28 (+translit) at layer 0, and 25 and 30 at the last layer. In context it gets \textit{worse} (20 and 25 at the last layer), which appears to happen because frequent one-letter words such as \textit{i} (\foreignlanguage{russian}{и} `and') become the nearest neighbor of many Cyrillic letters. 

PIXEL's input layer is driven by shape. It matches only 11--12 letters, and its confusions are visual look-alikes with a different sound: \foreignlanguage{russian}{р}$\rightarrow$p, \foreignlanguage{russian}{с}$\rightarrow$c, \foreignlanguage{russian}{у}$\rightarrow$y, \foreignlanguage{russian}{г}$\rightarrow$r, \foreignlanguage{russian}{п}$\rightarrow$n, \foreignlanguage{russian}{и}$\rightarrow$u, \foreignlanguage{russian}{ц}$\rightarrow$u, \foreignlanguage{russian}{ч}$\rightarrow$u, \foreignlanguage{russian}{ћ}$\rightarrow$h (see Table~\ref{tab:PIXEL-letter-mismatches} in Appendix~\ref{sec:char_confusion}). Rendered with PIXEL's renderer, these pairs are nearly identical images: after aligning for a script-specific offset, they differ in 0--6 of 256 PIXELs (\foreignlanguage{russian}{у}/y 0, \foreignlanguage{russian}{п}/n 1, \foreignlanguage{russian}{с}/c 2, \foreignlanguage{russian}{г}/r 2, \foreignlanguage{russian}{р}/p 5). At the last layer, PIXEL matches 24 (original) and 29 (+translit) letters, and the look-alike bias is overcome for \foreignlanguage{russian}{у}, \foreignlanguage{russian}{и}, \foreignlanguage{russian}{в} and \foreignlanguage{russian}{ч}, among others; the near-identical pairs \foreignlanguage{russian}{р}–p and \foreignlanguage{russian}{с}–c, however, stay matched to the look-alike throughout.

With script context, PIXEL resolves almost all the remaining confusions: at the last layer it matches 31 (original) and all 32 (+translit) letters. \foreignlanguage{russian}{с}, \foreignlanguage{russian}{г}, \foreignlanguage{russian}{п}, \foreignlanguage{russian}{ф}, \foreignlanguage{russian}{ц}, \foreignlanguage{russian}{ґ} and \foreignlanguage{russian}{ђ} move from their look-alike to their transliteration, and even the Latin letters with diacritics are aligned to their Cyrillic counterparts (\foreignlanguage{russian}{ч}$\rightarrow$č, \foreignlanguage{russian}{ш}$\rightarrow$š, \foreignlanguage{russian}{ћ}$\rightarrow$ć, \foreignlanguage{russian}{ђ}$\rightarrow$đ). Even \foreignlanguage{russian}{р}, visually nearly identical to p, is matched to r, though only narrowly; the only remaining miss is \foreignlanguage{russian}{ы}$\rightarrow$i (original). PIXEL's letter confusions in isolation thus mostly reflect missing script information rather than an inability to align the scripts.

To summarize, all models learn the correspondences between Cyrillic and Latin characters very well when trained with transliterated text. The character model learns them nearly perfectly even without it; the subword and PIXEL models benefit from parallel data. PIXEL models learn character correspondences even for false friend letters that look alike but are no phonetic correspondences. 

\subsection{Clustering of Sentence Representations}

\citet{salesky-etal-2023-multilingual} found that on layer 0, representations of PIXEL models cluster by script, while those of subword models cluster by language and family.
\citet{kesen-etal-2025-multilingual} found that in higher layers of PIXEL models, some languages start forming their own clusters.\footnote{Their study does not include models other than PIXEL models for comparison.}
We extend these analyses to subword and character models and to all layers.

\begin{figure*}[t]
    \centering
    \includegraphics[width=\textwidth]{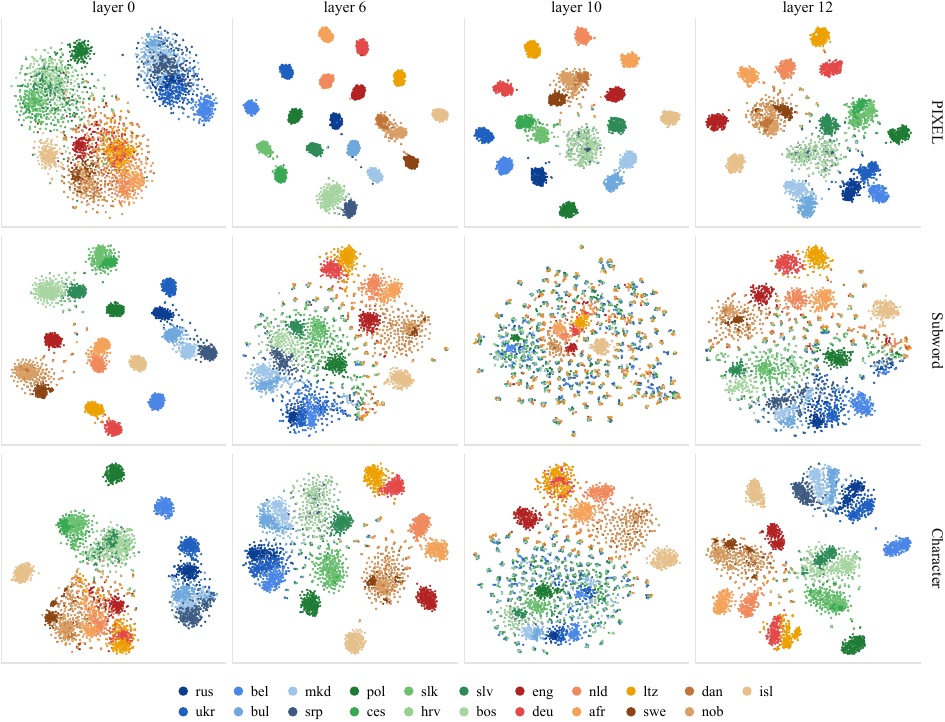}
    \caption{t-SNE maps of the representations for 200 parallel FLORES sentences (\textit{original} models, seed 1). 
    }
    \label{fig:tsne}
\end{figure*}

We take 200 sentences of the FLORES-200 development set in all 21 pretraining languages (4{,}200 sentences; the same 200 sentences in every language), each labelled with its script, family, language and content (the sentence it translates). For every layer, a sentence is represented by the mean of its hidden states. For each sentence, we classify its ten nearest neighbors (by cosine similarity) as translations of it, other sentences in the same language, sentences of related languages (same family and script), or other sentences, and compare these shares with those expected for random neighbors (Table~\ref{tab:neighbors}). We also visualize the representations with t-SNE (cosine distance, perplexity 30; \citealp{JMLR:v9:vandermaaten08a}) in Figure~\ref{fig:tsne}.

\begin{table}[t]
\centering
\small
\setlength{\tabcolsep}{4pt}
\begin{tabular}{llrrrr}
\toprule
 & Layer & Transl. & Same l. & Related l. & Other \\
\midrule
\multirow{4}{*}{PIXEL}     & 0  & 13.2 & 45.5 & 38.4 & 3.0 \\
                           & 6  &  2.3 & 92.8 &  4.9 & 0.0 \\
                           & 10 &  6.3 & 88.6 &  4.6 & 0.6 \\
                           & 12 & 12.6 & 82.4 &  4.3 & 0.7 \\
\midrule
\multirow{4}{*}{Subword}   & 0  &  8.1 & 86.7 &  5.2 & 0.0 \\
                           & 6  & 39.1 & 56.4 &  4.2 & 0.2 \\
                           & 10 & 66.1 & 30.9 &  2.7 & 0.4 \\
                           & 12 & 34.9 & 61.8 &  3.3 & 0.1 \\
\midrule
\multirow{4}{*}{Character} & 0  & 11.1 & 63.7 & 24.4 & 0.8 \\
                           & 6  & 16.9 & 75.8 &  7.2 & 0.2 \\
                           & 10 & 37.2 & 55.7 &  6.7 & 0.4 \\
                           & 12 & 14.7 & 78.1 &  7.1 & 0.0 \\
\midrule
Chance                     &    &  0.5 &  4.7 & 29.8 & 65.0 \\
\bottomrule
\end{tabular}
\caption{Composition of each sentence's ten nearest neighbors (\%), by relation to the sentence: translations of it, other sentences in the same language, sentences of other languages of the same family and script, and sentences in the other script or of the other family. \textit{Original} models, mean over three seeds. }
\label{tab:neighbors}
\end{table}

\paragraph{Language identity dominates, especially in PIXEL.}
In PIXEL's layer 6, 92.8\% of a sentence's neighbors are other sentences in the same language, and the t-SNE map shows 21 almost separate islands, one per language\footnote{
This may look like a contradiction to the sentence-level ABX probe, where PIXEL matches translations 99\% of the time. However, the ABX probe compares a translation with another sentence in the same language as the translation, while in the clustering, language can outweigh meaning. }.

\paragraph{Only the subword model clusters primarily by meaning in some layers.}
At its peak at layer 10, 66\% of its neighbors are translations, and its language clusters dissolve into small multi-colored groups of translations. It is also the only model whose neighbors regularly cross the script boundary: script agreement drops to 83\%, so about one neighbor in six is a translation in the other script. 
The character model reaches 37\% translations at its peak, also in layer 10, where its Slavic languages mix in the same way. PIXEL never gets beyond 13\%, and its neighbors stay within the same script throughout (97--100\%).
The subword and character models move away from content similarity in the last layer (subword 66$\rightarrow$35\%, character 37$\rightarrow$15\%) and are organized more by language again, with the closest languages in neighboring clusters (e.g.\ Croatian--Bosnian, Danish--Norwegian Bokmål). 

\paragraph{At the input layer, PIXEL and the character model group by related languages and script.}
38\% (PIXEL) and 24\% (character model) of the neighbors come from other languages of the same family and script, against 5\% for the subword model, whose token embeddings already contain strong hints on the language. In the t-SNE maps, PIXEL and the character model show three broad regions (Cyrillic Slavic, Latin-script Slavic and Germanic)  within which the languages overlap, while the subword model already separates each language into its own cluster. 

\paragraph{Discussion}
Our layer 0 results are similar to those of \citet{salesky-etal-2023-multilingual}, and like \citet{kesen-etal-2025-multilingual}, we see PIXEL models move from script to language clusters. In addition to their analysis, we show that subword models separate by language before contextualization, but then align by meaning; PIXEL models separate by script before contextualization and then by language, and meaning never really becomes dominant, in line with previous PIXEL probing work showing that semantics are not their strong side \citep{tatariya-etal-2024-pixology}; character models are somewhere in between. However, that language information is dominant does not necessarily imply that semantics are not also encoded. This would need to be tested e.g.\ by including language centering \citep{libovicky-etal-2020-language}. 

\section{Conclusion}

We tested the claim that PIXEL and character models can make better use of surface overlap between related languages than subword models, finding that this is true for isolated words: character and PIXEL models align true friends almost perfectly, even across scripts, in contrast to the subword models. 
For the same words in context however, the difference shrinks, and for full sentences it is absent: all models reach similar accuracy.

Across scripts, the visual input of PIXEL models is no clear advantage. The character model learns a near-complete Latin–Cyrillic transliteration table without any shared input units, and the subword model a largely correct one. 
These findings show that surface overlap matters most where context is missing; once it is available, all models find the correspondences between related languages generally well. Future work could test whether the advantage on isolated words also translates into better transfer to low-resource related languages and explore alignment of other script combinations. 

\section*{Limitations}

Our experiments are probes on toy models. We focus on encoder models, which are small and trained on relatively little data. 
Our subword tokenizer is trained exclusively on our relatively small number of pretraining languages, and with equal shares of languages. This differs from the common scenario of heavily multilingual tokenizers that are dominated by English, which would give most languages a worse representation (a higher fertility). 
And lastly, we explicitly focus on related languages, and on two scripts with a relatively high visual overlap; a case where it is particularly likely that PIXEL models will show their strengths. 

Also, as \citet{vonrad2026alignmenttransfertokenizationimpacts} show, representational alignment does not necessarily translate into cross-lingual transfer in downstream tasks. We emphasize that we study cross-lingual alignment, and make no claims about cross-lingual transfer. 

\section*{Acknowledgments}

This work was supported by the Wallenberg AI, Autonomous Systems and Software Program (WASP) funded by the Knut and Alice Wallenberg Foundation. The computations were enabled by the Berzelius resource provided by the Knut and Alice Wallenberg Foundation at the National Supercomputer Centre. 

\bibliography{custom}

@article{clark-etal-2022-canine,
    title = "Canine: Pre-training an Efficient Tokenization-Free Encoder for Language Representation",
    author = "Clark, Jonathan H.  and
      Garrette, Dan  and
      Turc, Iulia  and
      Wieting, John",
    editor = "Roark, Brian  and
      Nenkova, Ani",
    journal = "Transactions of the Association for Computational Linguistics",
    volume = "10",
    year = "2022",
    address = "Cambridge, MA",
    publisher = "MIT Press",
    url = "https://aclanthology.org/2022.tacl-1.5/",
    doi = "10.1162/tacl_a_00448",
    pages = "73--91"
}

@inproceedings{salesky-etal-2023-multilingual,
    title = "Multilingual Pixel Representations for Translation and Effective Cross-lingual Transfer",
    author = "Salesky, Elizabeth  and
      Verma, Neha  and
      Koehn, Philipp  and
      Post, Matt",
    editor = "Bouamor, Houda  and
      Pino, Juan  and
      Bali, Kalika",
    booktitle = "Proceedings of the 2023 Conference on Empirical Methods in Natural Language Processing",
    month = dec,
    year = "2023",
    address = "Singapore",
    publisher = "Association for Computational Linguistics",
    url = "https://aclanthology.org/2023.emnlp-main.854/",
    doi = "10.18653/v1/2023.emnlp-main.854",
    pages = "13845--13861"
}

@inproceedings{tatariya-etal-2024-pixology,
    title = "Pixology: Probing the Linguistic and Visual Capabilities of Pixel-based Language Models",
    author = "Tatariya, Kushal  and
      Araujo, Vladimir  and
      Bauwens, Thomas  and
      de Lhoneux, Miryam",
    editor = "Al-Onaizan, Yaser  and
      Bansal, Mohit  and
      Chen, Yun-Nung",
    booktitle = "Proceedings of the 2024 Conference on Empirical Methods in Natural Language Processing",
    month = nov,
    year = "2024",
    address = "Miami, Florida, USA",
    publisher = "Association for Computational Linguistics",
    url = "https://aclanthology.org/2024.emnlp-main.194/",
    doi = "10.18653/v1/2024.emnlp-main.194",
    pages = "3307--3320"
}

@article{JMLR:v9:vandermaaten08a,
  author  = {Laurens van der Maaten and Geoffrey Hinton},
  title   = {Visualizing Data using t-SNE},
  journal = {Journal of Machine Learning Research},
  year    = {2008},
  volume  = {9},
  number  = {86},
  pages   = {2579--2605},
  url     = {http://jmlr.org/papers/v9/vandermaaten08a.html}
}

@inproceedings{salesky-etal-2021-robust,
    title = "Robust Open-Vocabulary Translation from Visual Text Representations",
    author = "Salesky, Elizabeth  and
      Etter, David  and
      Post, Matt",
    editor = "Moens, Marie-Francine  and
      Huang, Xuanjing  and
      Specia, Lucia  and
      Yih, Scott Wen-tau",
    booktitle = "Proceedings of the 2021 Conference on Empirical Methods in Natural Language Processing",
    month = nov,
    year = "2021",
    address = "Online and Punta Cana, Dominican Republic",
    publisher = "Association for Computational Linguistics",
    url = "https://aclanthology.org/2021.emnlp-main.576/",
    doi = "10.18653/v1/2021.emnlp-main.576",
    pages = "7235--7252"
}

@inproceedings{faruqui-dyer-2014-improving,
    title = "Improving Vector Space Word Representations Using Multilingual Correlation",
    author = "Faruqui, Manaal  and
      Dyer, Chris",
    editor = "Wintner, Shuly  and
      Goldwater, Sharon  and
      Riezler, Stefan",
    booktitle = "Proceedings of the 14th Conference of the {E}uropean Chapter of the {A}ssociation for {C}omputational {L}inguistics",
    month = apr,
    year = "2014",
    address = "Gothenburg, Sweden",
    publisher = "Association for Computational Linguistics",
    url = "https://aclanthology.org/E14-1049/",
    doi = "10.3115/v1/E14-1049",
    pages = "462--471"
}

@misc{mikolov2013exploitingsimilaritieslanguagesmachine,
      title={Exploiting Similarities among Languages for Machine Translation}, 
      author={Tomas Mikolov and Quoc V. Le and Ilya Sutskever},
      year={2013},
      eprint={1309.4168},
      archivePrefix={arXiv},
      primaryClass={cs.CL},
      url={https://arxiv.org/abs/1309.4168}, 
}

@misc{kesen2026scalingmultilingualpretrainingpixel,
      title={Scaling Multilingual Pretraining of Pixel Language Models}, 
      author={Ilker Kesen and Jenny Kunz and Kasra Malihi and Desmond Elliott},
      year={2026},
      eprint={2610.29681},
      archivePrefix={arXiv},
      primaryClass={cs.CL},
      url={https://arxiv.org/abs/2610.29681}, 
}

@inproceedings{liu-etal-2025-transliterations,
    title = "How Transliterations Improve Crosslingual Alignment",
    author = {Liu, Yihong  and
      Wang, Mingyang  and
      Kargaran, Amir Hossein  and
      Imani, Ayyoob  and
      Xhelili, Orgest  and
      Ye, Haotian  and
      Ma, Chunlan  and
      Yvon, Fran{\c{c}}ois  and
      Sch{\"u}tze, Hinrich},
    editor = "Rambow, Owen  and
      Wanner, Leo  and
      Apidianaki, Marianna  and
      Al-Khalifa, Hend  and
      Eugenio, Barbara Di  and
      Schockaert, Steven",
    booktitle = "Proceedings of the 31st International Conference on Computational Linguistics",
    month = jan,
    year = "2025",
    address = "Abu Dhabi, UAE",
    publisher = "Association for Computational Linguistics",
    url = "https://aclanthology.org/2025.coling-main.165/",
    pages = "2417--2433"
}

@inproceedings{libovicky-etal-2022-dont,
    title = "Why don{'}t people use character-level machine translation?",
    author = "Libovick{\'y}, Jind{\v{r}}ich  and
      Schmid, Helmut  and
      Fraser, Alexander",
    editor = "Muresan, Smaranda  and
      Nakov, Preslav  and
      Villavicencio, Aline",
    booktitle = "Findings of the {A}ssociation for {C}omputational {L}inguistics: {ACL} 2022",
    month = may,
    year = "2022",
    address = "Dublin, Ireland",
    publisher = "Association for Computational Linguistics",
    url = "https://aclanthology.org/2022.findings-acl.194/",
    doi = "10.18653/v1/2022.findings-acl.194",
    pages = "2470--2485"
}

@article{xue-etal-2022-byt5,
    title = "{B}y{T}5: Towards a Token-Free Future with Pre-trained Byte-to-Byte Models",
    author = "Xue, Linting  and
      Barua, Aditya  and
      Constant, Noah  and
      Al-Rfou, Rami  and
      Narang, Sharan  and
      Kale, Mihir  and
      Roberts, Adam  and
      Raffel, Colin",
    editor = "Roark, Brian  and
      Nenkova, Ani",
    journal = "Transactions of the Association for Computational Linguistics",
    volume = "10",
    year = "2022",
    address = "Cambridge, MA",
    publisher = "MIT Press",
    url = "https://aclanthology.org/2022.tacl-1.17/",
    doi = "10.1162/tacl_a_00461",
    pages = "291--306"
}

@inproceedings{kaushal-mahowald-2022-tokens,
    title = "What do tokens know about their characters and how do they know it?",
    author = "Kaushal, Ayush  and
      Mahowald, Kyle",
    editor = "Carpuat, Marine  and
      de Marneffe, Marie-Catherine  and
      Meza Ruiz, Ivan Vladimir",
    booktitle = "Proceedings of the 2022 Conference of the {N}orth {A}merican Chapter of the {A}ssociation for {C}omputational {L}inguistics: Human Language Technologies",
    month = jul,
    year = "2022",
    address = "Seattle, United States",
    publisher = "Association for Computational Linguistics",
    url = "https://aclanthology.org/2022.naacl-main.179/",
    doi = "10.18653/v1/2022.naacl-main.179",
    pages = "2487--2507"
}

@inproceedings{shen-etal-2025-unaligned,
    title = "From Unaligned to Aligned: Scaling Multilingual {LLM}s with Multi-Way Parallel Corpora",
    author = "Shen, Yingli  and
      Lai, Wen  and
      Wang, Shuo  and
      Gao, Ge  and
      Luo, Kangyang  and
      Fraser, Alexander  and
      Sun, Maosong",
    editor = "Christodoulopoulos, Christos  and
      Chakraborty, Tanmoy  and
      Rose, Carolyn  and
      Peng, Violet",
    booktitle = "Proceedings of the 2025 Conference on Empirical Methods in Natural Language Processing",
    month = nov,
    year = "2025",
    address = "Suzhou, China",
    publisher = "Association for Computational Linguistics",
    url = "https://aclanthology.org/2025.emnlp-main.374/",
    doi = "10.18653/v1/2025.emnlp-main.374",
    pages = "7357--7379",
    ISBN = "979-8-89176-332-6"
}

@inproceedings{reid-artetxe-2023-role,
    title = "On the Role of Parallel Data in Cross-lingual Transfer Learning",
    author = "Reid, Machel  and
      Artetxe, Mikel",
    editor = "Rogers, Anna  and
      Boyd-Graber, Jordan  and
      Okazaki, Naoaki",
    booktitle = "Findings of the {A}ssociation for {C}omputational {L}inguistics: {ACL} 2023",
    month = jul,
    year = "2023",
    address = "Toronto, Canada",
    publisher = "Association for Computational Linguistics",
    url = "https://aclanthology.org/2023.findings-acl.372/",
    doi = "10.18653/v1/2023.findings-acl.372",
    pages = "5999--6006"
}

@misc{vonrad2026alignmenttransfertokenizationimpacts,
      title={Alignment without Transfer: Tokenization Impacts Cross-lingual Representations during Multilingual Language Model Pretraining}, 
      author={Jonathan von Rad and Pontus Stenetorp and Yao Lu},
      year={2026},
      eprint={2611.27491},
      archivePrefix={arXiv},
      primaryClass={cs.CL},
      url={https://arxiv.org/abs/2611.27491}, 
}

@inproceedings{
Cao2020Multilingual,
title={Multilingual Alignment of Contextual Word Representations},
author={Steven Cao and Nikita Kitaev and Dan Klein},
booktitle={International Conference on Learning Representations},
year={2020},
url={https://openreview.net/forum?id=r1xCMyBtPS}
}

@inproceedings{NEURIPS2019_c04c19c2,
 author = {Conneau, Alexis and Lample, Guillaume},
 booktitle = {Advances in Neural Information Processing Systems},
 editor = {H. Wallach and H. Larochelle and A. Beygelzimer and F. d\textquotesingle Alch\'{e}-Buc and E. Fox and R. Garnett},
 pages = {},
 publisher = {Curran Associates, Inc.},
 title = {Cross-lingual Language Model Pretraining},
 url = {https://proceedings.neurips.cc/paper_files/paper/2019/file/c04c19c2c2474dbf5f7ac4372c5b9af1-Paper.pdf},
 volume = {32},
 year = {2019}
}

@inproceedings{purkayastha-etal-2023-romanization,
    title = "{R}omanization-based Large-scale Adaptation of Multilingual Language Models",
    author = "Purkayastha, Sukannya  and
      Ruder, Sebastian  and
      Pfeiffer, Jonas  and
      Gurevych, Iryna  and
      Vuli{\'c}, Ivan",
    editor = "Bouamor, Houda  and
      Pino, Juan  and
      Bali, Kalika",
    booktitle = "Findings of the {A}ssociation for {C}omputational {L}inguistics: {EMNLP} 2023",
    month = dec,
    year = "2023",
    address = "Singapore",
    publisher = "Association for Computational Linguistics",
    url = "https://aclanthology.org/2023.findings-emnlp.538/",
    doi = "10.18653/v1/2023.findings-emnlp.538",
    pages = "7996--8005"
}

@inproceedings{jung-etal-2026-happiness,
    title = "Happiness is Sharing a Vocabulary: A Study of Transliteration Methods",
    author = "Jung, Haeji  and
      Kim, Jinju  and
      Kim, Kyungjin  and
      Roh, Youjeong  and
      Mortensen, David R.",
    editor = "Demberg, Vera  and
      Inui, Kentaro  and
      Marquez, Llu{\'i}s",
    booktitle = "Proceedings of the 19th Conference of the {E}uropean Chapter of the {A}ssociation for {C}omputational {L}inguistics (Volume 1: Long Papers)",
    month = mar,
    year = "2026",
    address = "Rabat, Morocco",
    publisher = "Association for Computational Linguistics",
    url = "https://aclanthology.org/2026.eacl-long.365/",
    doi = "10.18653/v1/2026.eacl-long.365",
    pages = "7797--7816",
    ISBN = "979-8-89176-380-7"
}

@misc{zhang2026formtransferallpretraining,
      title={One Form to Transfer Them All: Pretraining Multilingual Language Models Beyond Native Orthography}, 
      author={Muge Zhang and Aaron Jencks and Krishna Badikela and Yulia Tsvetkov and Sachin Kumar},
      year={2026},
      eprint={2608.25904},
      archivePrefix={arXiv},
      primaryClass={cs.CL},
      url={https://arxiv.org/abs/2608.25904}, 
}

@book{corbett1993slavonic,
  title={The {S}lavonic languages},
  author={Corbett, Greville and Comrie, Bernard},
  doi={https://doi.org/10.4324/9781136861376},
address={London},
  year={1993},
  publisher={Routledge}
}

@inproceedings{qi-etal-2020-stanza,
    title = "{S}tanza: A Python Natural Language Processing Toolkit for Many Human Languages",
    author = "Qi, Peng  and
      Zhang, Yuhao  and
      Zhang, Yuhui  and
      Bolton, Jason  and
      Manning, Christopher D.",
    editor = "Celikyilmaz, Asli  and
      Wen, Tsung-Hsien",
    booktitle = "Proceedings of the 58th Annual Meeting of the {A}ssociation for {C}omputational {L}inguistics: System Demonstrations",
    month = jul,
    year = "2020",
    address = "Online",
    publisher = "Association for Computational Linguistics",
    url = "https://aclanthology.org/2020.acl-demos.14/",
    doi = "10.18653/v1/2020.acl-demos.14",
    pages = "101--108"
}

@inproceedings{
penedo2025fineweb,
title={FineWeb2: One Pipeline to Scale Them All {\textemdash} Adapting Pre-Training Data Processing to Every Language},
author={Guilherme Penedo and Hynek Kydl{\'\i}{\v{c}}ek and Vinko Sabol{\v{c}}ec and Bettina Messmer and Negar Foroutan and Amir Hossein Kargaran and Colin Raffel and Martin Jaggi and Leandro Von Werra and Thomas Wolf},
booktitle={Second Conference on Language Modeling},
year={2025},
url={https://openreview.net/forum?id=jnRBe6zatP}
}

@inproceedings{warner-etal-2025-smarter,
    title = "Smarter, Better, Faster, Longer: A Modern Bidirectional Encoder for Fast, Memory Efficient, and Long Context Finetuning and Inference",
    author = {Warner, Benjamin  and
      Chaffin, Antoine  and
      Clavi{\'e}, Benjamin  and
      Weller, Orion  and
      Hallstr{\"o}m, Oskar  and
      Taghadouini, Said  and
      Gallagher, Alexis  and
      Biswas, Raja  and
      Ladhak, Faisal  and
      Aarsen, Tom  and
      Adams, Griffin Thomas  and
      Howard, Jeremy  and
      Poli, Iacopo},
    editor = "Che, Wanxiang  and
      Nabende, Joyce  and
      Shutova, Ekaterina  and
      Pilehvar, Mohammad Taher",
    booktitle = "Proceedings of the 63rd Annual Meeting of the {A}ssociation for {C}omputational {L}inguistics (Volume 1: Long Papers)",
    month = jul,
    year = "2025",
    address = "Vienna, Austria",
    publisher = "Association for Computational Linguistics",
    url = "https://aclanthology.org/2025.acl-long.127/",
    doi = "10.18653/v1/2025.acl-long.127",
    pages = "2526--2547",
    ISBN = "979-8-89176-251-0"
}

@inproceedings{conneau-etal-2020-emerging,
    title = "Emerging Cross-lingual Structure in Pretrained Language Models",
    author = "Conneau, Alexis  and
      Wu, Shijie  and
      Li, Haoran  and
      Zettlemoyer, Luke  and
      Stoyanov, Veselin",
    editor = "Jurafsky, Dan  and
      Chai, Joyce  and
      Schluter, Natalie  and
      Tetreault, Joel",
    booktitle = "Proceedings of the 58th Annual Meeting of the {A}ssociation for {C}omputational {L}inguistics",
    month = jul,
    year = "2020",
    address = "Online",
    publisher = "Association for Computational Linguistics",
    url = "https://aclanthology.org/2020.acl-main.536/",
    doi = "10.18653/v1/2020.acl-main.536",
    pages = "6022--6034"
}

@inproceedings{libovicky-etal-2020-language,
    title = "On the Language Neutrality of Pre-trained Multilingual Representations",
    author = "Libovick{\'y}, Jind{\v{r}}ich  and
      Rosa, Rudolf  and
      Fraser, Alexander",
    editor = "Cohn, Trevor  and
      He, Yulan  and
      Liu, Yang",
    booktitle = "Findings of the {A}ssociation for {C}omputational {L}inguistics: {EMNLP} 2020",
    month = nov,
    year = "2020",
    address = "Online",
    publisher = "Association for Computational Linguistics",
    url = "https://aclanthology.org/2020.findings-emnlp.150/",
    doi = "10.18653/v1/2020.findings-emnlp.150",
    pages = "1663--1674"
}

@inproceedings{hammerl-etal-2025-beyond,
    title = "Beyond Literal Token Overlap: Token Alignability for Multilinguality",
    author = {H{\"a}mmerl, Katharina  and
      Limisiewicz, Tomasz  and
      Libovick{\'y}, Jind{\v{r}}ich  and
      Fraser, Alexander},
    editor = "Chiruzzo, Luis  and
      Ritter, Alan  and
      Wang, Lu",
    booktitle = "Proceedings of the 2025 Conference of the Nations of the {A}mericas Chapter of the {A}ssociation for {C}omputational {L}inguistics: Human Language Technologies (Volume 2: Short Papers)",
    month = apr,
    year = "2025",
    address = "Albuquerque, New Mexico",
    publisher = "Association for Computational Linguistics",
    url = "https://aclanthology.org/2025.naacl-short.63/",
    doi = "10.18653/v1/2025.naacl-short.63",
    pages = "756--767",
    ISBN = "979-8-89176-190-2"
}

@misc{brillant2026tokenizingcrosslingualhomographs,
      title={Tokenizing Crosslingual Homographs}, 
      author={Rotem Brillant and Yuval Pinter},
      year={2026},
      eprint={2607.17689},
      archivePrefix={arXiv},
      primaryClass={cs.CL},
      url={https://arxiv.org/abs/2607.17689}, 
}

@inproceedings{limisiewicz-etal-2023-tokenization,
    title = "Tokenization Impacts Multilingual Language Modeling: Assessing Vocabulary Allocation and Overlap Across Languages",
    author = "Limisiewicz, Tomasz  and
      Balhar, Ji{\v{r}}{\'i}  and
      Mare{\v{c}}ek, David",
    editor = "Rogers, Anna  and
      Boyd-Graber, Jordan  and
      Okazaki, Naoaki",
    booktitle = "Findings of the {A}ssociation for {C}omputational {L}inguistics: {ACL} 2023",
    month = jul,
    year = "2023",
    address = "Toronto, Canada",
    publisher = "Association for Computational Linguistics",
    url = "https://aclanthology.org/2023.findings-acl.350/",
    doi = "10.18653/v1/2023.findings-acl.350",
    pages = "5661--5681"
}

@misc{k2020crosslingualabilitymultilingualbert,
      title={Cross-Lingual Ability of Multilingual BERT: An Empirical Study}, 
      author={Karthikeyan K and Zihan Wang and Stephen Mayhew and Dan Roth},
      year={2020},
      eprint={1912.07840},
      archivePrefix={arXiv},
      primaryClass={cs.CL},
      url={https://arxiv.org/abs/1912.07840}, 
}

@inproceedings{wu-dredze-2019-beto,
    title = "Beto, Bentz, Becas: The Surprising Cross-Lingual Effectiveness of {BERT}",
    author = "Wu, Shijie  and
      Dredze, Mark",
    editor = "Inui, Kentaro  and
      Jiang, Jing  and
      Ng, Vincent  and
      Wan, Xiaojun",
    booktitle = "Proceedings of the 2019 Conference on Empirical Methods in Natural Language Processing and the 9th International Joint Conference on Natural Language Processing ({EMNLP}-{IJCNLP})",
    month = nov,
    year = "2019",
    address = "Hong Kong, China",
    publisher = "Association for Computational Linguistics",
    url = "https://aclanthology.org/D19-1077/",
    doi = "10.18653/v1/D19-1077",
    pages = "833--844"
}

@inproceedings{kallini-etal-2025-false,
    title = "False {F}riends Are Not Foes: Investigating Vocabulary Overlap in Multilingual Language Models",
    author = "Kallini, Julie  and
      Jurafsky, Dan  and
      Potts, Christopher  and
      Bartelds, Martijn",
    editor = "Christodoulopoulos, Christos  and
      Chakraborty, Tanmoy  and
      Rose, Carolyn  and
      Peng, Violet",
    booktitle = "Findings of the {A}ssociation for {C}omputational {L}inguistics: {EMNLP} 2025",
    month = nov,
    year = "2025",
    address = "Suzhou, China",
    publisher = "Association for Computational Linguistics",
    url = "https://aclanthology.org/2025.findings-emnlp.1153/",
    doi = "10.18653/v1/2025.findings-emnlp.1153",
    pages = "21138--21154",
    ISBN = "979-8-89176-335-7"
}

@inproceedings{kesen-etal-2025-multilingual,
    title = "Multilingual Pretraining for Pixel Language Models",
    author = "Kesen, Ilker  and
      Lotz, Jonas F.  and
      Ziegler, Ingo  and
      Rust, Phillip  and
      Elliott, Desmond",
    editor = "Christodoulopoulos, Christos  and
      Chakraborty, Tanmoy  and
      Rose, Carolyn  and
      Peng, Violet",
    booktitle = "Proceedings of the 2025 Conference on Empirical Methods in Natural Language Processing",
    month = nov,
    year = "2025",
    address = "Suzhou, China",
    publisher = "Association for Computational Linguistics",
    url = "https://aclanthology.org/2025.emnlp-main.1504/",
    doi = "10.18653/v1/2025.emnlp-main.1504",
    pages = "29594--29611",
    ISBN = "979-8-89176-332-6"
}

@inproceedings{de-seyssel-etal-2025-discriminating,
    title = "Discriminating Form and Meaning in Multilingual Models with Minimal-Pair {ABX} Tasks",
    author = "de Seyssel, Maureen  and
      Chi, Jie  and
      Seto, Skyler  and
      Ter Hoeve, Maartje  and
      Fedzechkina, Masha  and
      Schluter, Natalie",
    editor = "Christodoulopoulos, Christos  and
      Chakraborty, Tanmoy  and
      Rose, Carolyn  and
      Peng, Violet",
    booktitle = "Proceedings of the 2025 Conference on Empirical Methods in Natural Language Processing",
    month = nov,
    year = "2025",
    address = "Suzhou, China",
    publisher = "Association for Computational Linguistics",
    url = "https://aclanthology.org/2025.emnlp-main.1210/",
    doi = "10.18653/v1/2025.emnlp-main.1210",
    pages = "23704--23725",
    ISBN = "979-8-89176-332-6"
}

@inproceedings{
rust2023language,
title={Language Modelling with Pixels},
author={Phillip Rust and Jonas F. Lotz and Emanuele Bugliarello and Elizabeth Salesky and Miryam de Lhoneux and Desmond Elliott},
booktitle={The Eleventh International Conference on Learning Representations },
year={2023},
url={https://openreview.net/forum?id=FkSp8VW8RjH}
}

@inproceedings{conneau-etal-2020-unsupervised,
    title = "Unsupervised Cross-lingual Representation Learning at Scale",
    author = "Conneau, Alexis  and
      Khandelwal, Kartikay  and
      Goyal, Naman  and
      Chaudhary, Vishrav  and
      Wenzek, Guillaume  and
      Guzm{\'a}n, Francisco  and
      Grave, Edouard  and
      Ott, Myle  and
      Zettlemoyer, Luke  and
      Stoyanov, Veselin",
    editor = "Jurafsky, Dan  and
      Chai, Joyce  and
      Schluter, Natalie  and
      Tetreault, Joel",
    booktitle = "Proceedings of the 58th Annual Meeting of the {A}ssociation for {C}omputational {L}inguistics",
    month = jul,
    year = "2020",
    address = "Online",
    publisher = "Association for Computational Linguistics",
    url = "https://aclanthology.org/2020.acl-main.747/",
    doi = "10.18653/v1/2020.acl-main.747",
    pages = "8440--8451"
}

@article{edman-etal-2024-character,
    title = "Are Character-level Translations Worth the Wait? Comparing {B}y{T}5 and m{T}5 for Machine Translation",
    author = "Edman, Lukas  and
      Sarti, Gabriele  and
      Toral, Antonio  and
      van Noord, Gertjan  and
      Bisazza, Arianna",
    journal = "Transactions of the Association for Computational Linguistics",
    volume = "12",
    year = "2024",
    address = "Cambridge, MA",
    publisher = "MIT Press",
    url = "https://aclanthology.org/2024.tacl-1.22/",
    doi = "10.1162/tacl_a_00651",
    pages = "392--410"
}

\appendix

\section{Character Confusion in PIXEL}
\label{sec:char_confusion}

This section contains the tables with detailed confusion matrices for the PIXEL character confusion analysis in Section~\ref{sec:char_alignment}. 
Tables~\ref{tab:PIXEL-letter-mismatches} and~\ref{tab:PIXEL-letter-mismatches_context} list, for each of the 32 Cyrillic letters, the nearest Latin letter in PIXEL's representations at every layer, for isolated letters and for letters in script context. 

The tables show that without context (Table~\ref{tab:PIXEL-letter-mismatches}), the confusions at the input layer are almost all visual look-alikes (e.g.\ \foreignlanguage{russian}{р}$\rightarrow$p, \foreignlanguage{russian}{с}$\rightarrow$c, \foreignlanguage{russian}{у}$\rightarrow$y), and some of them persist up to the last layer. 
In context (Table~\ref{tab:PIXEL-letter-mismatches_context}), most of them are resolved within the first few layers, in particular with \textit{+translit}, where all 32 letters are matched from the middle layers on.

\providecommand{\multiple}[1]{\textcolor{gray}{#1}}
\begin{table*}[t]
\centering
\small
\setlength{\tabcolsep}{3.2pt}
\begin{tabular}{lccccccccccccc}
\toprule
Cyrillic & 0 & 1 & 2 & 3 & 4 & 5 & 6 & 7 & 8 & 9 & 10 & 11 & 12 \\
\midrule
\multicolumn{14}{l}{\textit{original}} \\
\addlinespace[2pt]
\foreignlanguage{russian}{б} (b) & \multiple{\textit{č}/\textit{č}/\textit{o}} & \checkmark & \checkmark & \checkmark & \checkmark & \checkmark & \checkmark & \checkmark & \checkmark & \checkmark & \checkmark & \checkmark & \checkmark \\
\foreignlanguage{russian}{в} (v) & \textit{s} & \checkmark & \checkmark & \checkmark & \checkmark & \checkmark & \checkmark & \checkmark & \checkmark & \checkmark & \checkmark & \checkmark & \checkmark \\
\foreignlanguage{russian}{г} (g/h) & \textit{r} & \textit{r} & \textit{r} & \textit{r} & \textit{r} & \textit{r} & \textit{r} & \textit{r} & \textit{r} & \textit{r} & \multiple{\textit{r}/\textit{r}/\checkmark} & \multiple{\textit{r}/\textit{r}/\checkmark} & \multiple{\textit{r}/\textit{r}/\checkmark} \\
\foreignlanguage{russian}{д} (d) & \multiple{\textit{q}/\textit{q}/\checkmark} & \checkmark & \checkmark & \checkmark & \checkmark & \checkmark & \checkmark & \checkmark & \multiple{\checkmark/\checkmark/\textit{p}} & \multiple{\checkmark/\checkmark/\textit{p}} & \multiple{\checkmark/\checkmark/\textit{p}} & \multiple{\checkmark/\checkmark/\textit{p}} & \multiple{\checkmark/\checkmark/\textit{p}} \\
\foreignlanguage{russian}{ж} (ž/z/j) & \textit{x} & \textit{x} & \textit{x} & \textit{x} & \textit{x} & \multiple{\checkmark/\checkmark/\textit{x}} & \checkmark & \checkmark & \checkmark & \checkmark & \checkmark & \checkmark & \checkmark \\
\foreignlanguage{russian}{и} (i/y) & \textit{u} & \checkmark & \checkmark & \checkmark & \checkmark & \checkmark & \checkmark & \checkmark & \checkmark & \checkmark & \checkmark & \checkmark & \checkmark \\
\foreignlanguage{russian}{л} (l) & \textit{n} & \multiple{\textit{n}/\textit{n}/\textit{x}} & \textit{n} & \multiple{\textit{x}/\textit{x}/\textit{n}} & \multiple{\checkmark/\textit{n}/\textit{h}} & \multiple{\checkmark/\textit{n}/\textit{x}} & \multiple{\checkmark/\textit{n}/\textit{x}} & \multiple{\checkmark/\checkmark/\textit{n}} & \multiple{\checkmark/\checkmark/\textit{n}} & \checkmark & \checkmark & \checkmark & \checkmark \\
\foreignlanguage{russian}{п} (p) & \textit{n} & \textit{n} & \textit{n} & \textit{n} & \textit{n} & \textit{n} & \textit{n} & \textit{n} & \textit{n} & \textit{n} & \multiple{\textit{n}/\textit{n}/\checkmark} & \multiple{\checkmark/\checkmark/\textit{n}} & \multiple{\checkmark/\checkmark/\textit{n}} \\
\foreignlanguage{russian}{р} (r) & \textit{p} & \textit{p} & \textit{p} & \textit{p} & \textit{p} & \textit{p} & \textit{p} & \textit{p} & \textit{p} & \textit{p} & \textit{p} & \textit{p} & \textit{p} \\
\foreignlanguage{russian}{с} (s) & \textit{c} & \textit{c} & \textit{c} & \textit{c} & \textit{c} & \textit{c} & \textit{c} & \textit{c} & \textit{c} & \textit{c} & \textit{c} & \textit{c} & \textit{c} \\
\foreignlanguage{russian}{у} (u) & \textit{y} & \textit{y} & \textit{y} & \textit{y} & \textit{y} & \checkmark & \checkmark & \checkmark & \checkmark & \checkmark & \checkmark & \checkmark & \checkmark \\
\foreignlanguage{russian}{ф} (f) & \textit{g} & \multiple{\textit{đ}/\textit{đ}/\textit{w}} & \textit{đ} & \textit{đ} & \textit{đ} & \textit{đ} & \multiple{\textit{đ}/\textit{đ}/\textit{č}} & \multiple{\textit{č}/\textit{č}/\textit{đ}} & \multiple{\textit{č}/\textit{č}/\textit{đ}} & \multiple{\textit{č}/\textit{č}/\textit{đ}} & \multiple{\textit{č}/\textit{č}/\textit{đ}} & \multiple{\textit{č}/\textit{č}/\textit{q}} & \multiple{\textit{č}/\textit{č}/\textit{q}} \\
\foreignlanguage{russian}{ц} (c) & \textit{u} & \multiple{\textit{u}/\textit{u}/\textit{q}} & \multiple{\textit{q}/\textit{q}/\textit{u}} & \multiple{\textit{u}/\textit{u}/\textit{q}} & \multiple{\textit{u}/\textit{u}/\textit{q}} & \textit{q} & \textit{q} & \textit{q} & \textit{q} & \textit{q} & \multiple{\textit{q}/\textit{q}/\checkmark} & \multiple{\textit{q}/\textit{q}/\checkmark} & \multiple{\textit{q}/\textit{q}/\checkmark} \\
\foreignlanguage{russian}{ґ} (g) & \textit{r} & \textit{r} & \multiple{\textit{č}/\textit{r}/\textit{f}} & \multiple{\textit{đ}/\textit{r}/\textit{j}} & \multiple{\textit{č}/\textit{đ}/\textit{r}} & \multiple{\textit{č}/\textit{đ}/\textit{f}} & \multiple{\textit{č}/\textit{đ}/\textit{f}} & \multiple{\textit{đ}/\textit{đ}/\textit{č}} & \textit{đ} & \textit{đ} & \multiple{\textit{đ}/\textit{đ}/\textit{q}} & \multiple{\textit{đ}/\textit{đ}/\textit{q}} & \multiple{\textit{đ}/\textit{đ}/\textit{q}} \\
\foreignlanguage{russian}{й} (j) & \multiple{\textit{ž}/\textit{ž}/\textit{n}} & \textit{ž} & \multiple{\textit{ž}/\textit{ž}/\textit{š}} & \multiple{\textit{š}/\checkmark/\textit{ž}} & \multiple{\checkmark/\checkmark/\textit{š}} & \multiple{\checkmark/\checkmark/\textit{š}} & \checkmark & \checkmark & \checkmark & \checkmark & \checkmark & \checkmark & \checkmark \\
\foreignlanguage{russian}{ы} (y) & \textit{i} & \multiple{\textit{u}/\textit{i}/\textit{a}} & \multiple{\textit{i}/\textit{i}/\textit{a}} & \textit{a} & \textit{i} & \textit{i} & \multiple{\textit{i}/\textit{i}/\checkmark} & \multiple{\textit{i}/\textit{i}/\checkmark} & \multiple{\textit{i}/\textit{i}/\checkmark} & \textit{i} & \multiple{\textit{i}/\textit{i}/\checkmark} & \textit{i} & \textit{i} \\
\foreignlanguage{russian}{э} (e) & \textit{a} & \textit{a} & \multiple{\checkmark/\checkmark/\textit{a}} & \multiple{\checkmark/\checkmark/\textit{a}} & \multiple{\checkmark/\checkmark/\textit{a}} & \checkmark & \checkmark & \checkmark & \checkmark & \checkmark & \checkmark & \checkmark & \checkmark \\
\foreignlanguage{russian}{ч} (č/c) & \textit{u} & \textit{u} & \textit{u} & \multiple{\textit{u}/\textit{u}/\textit{v}} & \multiple{\textit{u}/\textit{v}/\checkmark} & \multiple{\checkmark/\checkmark/\textit{h}} & \checkmark & \checkmark & \checkmark & \checkmark & \checkmark & \checkmark & \multiple{\checkmark/\checkmark/\textit{ć}} \\
\foreignlanguage{russian}{ш} (š/s) & \textit{u} & \textit{m} & \textit{m} & \multiple{\textit{m}/\textit{m}/\checkmark} & \multiple{\textit{m}/\textit{m}/\checkmark} & \checkmark & \checkmark & \checkmark & \checkmark & \checkmark & \checkmark & \checkmark & \checkmark \\
\foreignlanguage{russian}{ћ} (ć/c) & \textit{h} & \textit{h} & \multiple{\checkmark/\checkmark/\textit{h}} & \checkmark & \checkmark & \checkmark & \checkmark & \checkmark & \checkmark & \checkmark & \checkmark & \checkmark & \checkmark \\
\foreignlanguage{russian}{ђ} (đ/d) & \textit{h} & \textit{h} & \checkmark & \checkmark & \checkmark & \checkmark & \checkmark & \multiple{\checkmark/\checkmark/\textit{ć}} & \multiple{\checkmark/\checkmark/\textit{ć}} & \multiple{\checkmark/\checkmark/\textit{ć}} & \multiple{\checkmark/\checkmark/\textit{ć}} & \multiple{\checkmark/\checkmark/\textit{ć}} & \multiple{\textit{ć}/\textit{š}/\checkmark} \\
\addlinespace[2pt]
matched & 11.3 & 15 & 17.3 & 18.3 & 19.3 & 22.3 & 23.7 & 23.7 & 23.3 & 23.3 & 24.7 & 24.7 & 24 \\
\midrule
\multicolumn{14}{l}{\textit{+translit}} \\
\addlinespace[2pt]
\foreignlanguage{russian}{б} (b) & \textit{o} & \checkmark & \checkmark & \checkmark & \checkmark & \checkmark & \checkmark & \checkmark & \checkmark & \checkmark & \checkmark & \checkmark & \checkmark \\
\foreignlanguage{russian}{в} (v) & \textit{s} & \checkmark & \checkmark & \checkmark & \checkmark & \checkmark & \checkmark & \checkmark & \checkmark & \multiple{\checkmark/\checkmark/\textit{w}} & \multiple{\checkmark/\checkmark/\textit{w}} & \checkmark & \multiple{\checkmark/\checkmark/\textit{w}} \\
\foreignlanguage{russian}{г} (g/h) & \textit{r} & \textit{r} & \multiple{\textit{r}/\textit{r}/\checkmark} & \multiple{\checkmark/\checkmark/\textit{r}} & \multiple{\checkmark/\checkmark/\textit{r}} & \multiple{\checkmark/\checkmark/\textit{r}} & \checkmark & \checkmark & \checkmark & \checkmark & \checkmark & \checkmark & \checkmark \\
\foreignlanguage{russian}{ж} (ž/z/j) & \textit{x} & \textit{x} & \multiple{\checkmark/\checkmark/\textit{x}} & \checkmark & \checkmark & \checkmark & \checkmark & \checkmark & \checkmark & \checkmark & \checkmark & \checkmark & \checkmark \\
\foreignlanguage{russian}{и} (i/y) & \textit{u} & \checkmark & \checkmark & \checkmark & \checkmark & \checkmark & \checkmark & \checkmark & \checkmark & \checkmark & \checkmark & \checkmark & \checkmark \\
\foreignlanguage{russian}{л} (l) & \multiple{\textit{x}/\textit{x}/\textit{n}} & \multiple{\textit{x}/\textit{x}/\textit{n}} & \multiple{\checkmark/\checkmark/\textit{n}} & \checkmark & \checkmark & \checkmark & \checkmark & \checkmark & \multiple{\checkmark/\checkmark/\textit{p}} & \multiple{\checkmark/\checkmark/\textit{p}} & \multiple{\checkmark/\checkmark/\textit{p}} & \checkmark & \multiple{\checkmark/\checkmark/\textit{p}} \\
\foreignlanguage{russian}{п} (p) & \textit{n} & \textit{n} & \multiple{\textit{n}/\textit{n}/\checkmark} & \checkmark & \checkmark & \checkmark & \checkmark & \checkmark & \checkmark & \checkmark & \checkmark & \checkmark & \checkmark \\
\foreignlanguage{russian}{р} (r) & \textit{p} & \textit{p} & \textit{p} & \textit{p} & \textit{p} & \textit{p} & \textit{p} & \textit{p} & \textit{p} & \textit{p} & \textit{p} & \textit{p} & \textit{p} \\
\foreignlanguage{russian}{с} (s) & \textit{c} & \textit{c} & \textit{c} & \textit{c} & \textit{c} & \textit{c} & \textit{c} & \textit{c} & \textit{c} & \textit{c} & \textit{c} & \textit{c} & \textit{c} \\
\foreignlanguage{russian}{у} (u) & \textit{y} & \textit{y} & \textit{y} & \multiple{\checkmark/\checkmark/\textit{y}} & \checkmark & \checkmark & \checkmark & \checkmark & \checkmark & \checkmark & \checkmark & \checkmark & \checkmark \\
\foreignlanguage{russian}{ф} (f) & \textit{g} & \multiple{\textit{w}/\textit{g}/\textit{đ}} & \multiple{\textit{w}/\checkmark/\textit{đ}} & \checkmark & \checkmark & \checkmark & \checkmark & \checkmark & \checkmark & \checkmark & \checkmark & \checkmark & \checkmark \\
\foreignlanguage{russian}{ц} (c) & \textit{u} & \multiple{\textit{u}/\textit{u}/\textit{q}} & \textit{q} & \textit{q} & \multiple{\checkmark/\checkmark/\textit{q}} & \multiple{\checkmark/\checkmark/\textit{q}} & \checkmark & \checkmark & \checkmark & \checkmark & \checkmark & \checkmark & \checkmark \\
\foreignlanguage{russian}{ґ} (g) & \textit{r} & \multiple{\textit{r}/\textit{r}/\textit{č}} & \multiple{\textit{č}/\textit{f}/\checkmark} & \multiple{\checkmark/\checkmark/\textit{đ}} & \checkmark & \multiple{\checkmark/\textit{đ}/\textit{f}} & \multiple{\checkmark/\checkmark/\textit{f}} & \multiple{\checkmark/\textit{đ}/\textit{f}} & \multiple{\checkmark/\textit{đ}/\textit{f}} & \multiple{\checkmark/\textit{đ}/\textit{f}} & \multiple{\checkmark/\textit{đ}/\textit{f}} & \multiple{\checkmark/\textit{đ}/\textit{f}} & \multiple{\checkmark/\textit{đ}/\textit{f}} \\
\foreignlanguage{russian}{й} (j) & \multiple{\textit{ž}/\textit{ž}/\textit{n}} & \multiple{\checkmark/\checkmark/\textit{ž}} & \checkmark & \checkmark & \checkmark & \checkmark & \checkmark & \checkmark & \checkmark & \checkmark & \checkmark & \checkmark & \checkmark \\
\foreignlanguage{russian}{ы} (y) & \textit{i} & \multiple{\textit{i}/\textit{u}/\textit{a}} & \multiple{\checkmark/\checkmark/\textit{u}} & \checkmark & \checkmark & \checkmark & \checkmark & \checkmark & \checkmark & \checkmark & \checkmark & \checkmark & \checkmark \\
\foreignlanguage{russian}{э} (e) & \textit{a} & \multiple{\checkmark/\checkmark/\textit{a}} & \checkmark & \checkmark & \checkmark & \checkmark & \checkmark & \checkmark & \checkmark & \checkmark & \checkmark & \checkmark & \checkmark \\
\foreignlanguage{russian}{ч} (č/c) & \textit{u} & \textit{u} & \checkmark & \checkmark & \checkmark & \checkmark & \checkmark & \checkmark & \checkmark & \checkmark & \checkmark & \checkmark & \checkmark \\
\foreignlanguage{russian}{ш} (š/s) & \textit{u} & \textit{m} & \checkmark & \checkmark & \checkmark & \checkmark & \checkmark & \checkmark & \checkmark & \checkmark & \checkmark & \checkmark & \checkmark \\
\foreignlanguage{russian}{ћ} (ć/c) & \textit{h} & \textit{h} & \checkmark & \checkmark & \checkmark & \checkmark & \checkmark & \checkmark & \checkmark & \checkmark & \checkmark & \checkmark & \checkmark \\
\foreignlanguage{russian}{ђ} (đ/d) & \textit{h} & \multiple{\textit{h}/\textit{h}/\checkmark} & \checkmark & \checkmark & \checkmark & \checkmark & \checkmark & \checkmark & \checkmark & \checkmark & \checkmark & \checkmark & \checkmark \\
\addlinespace[2pt]
matched & 12 & 16.7 & 24.3 & 28 & 29.3 & 28.7 & 29.7 & 29.3 & 29 & 28.7 & 28.7 & 29.3 & 28.7 \\
\bottomrule
\end{tabular}
\caption{PIXEL: nearest Latin letter of each Cyrillic letter per layer, without context. \checkmark: the nearest Latin letter is the transliteration; letters separated by / (grey): the 3 seeds disagree. Matched: mean number of the 32 letters whose nearest Latin letter is a transliteration. Letters matched at every layer and seed are omitted. }
\label{tab:PIXEL-letter-mismatches}
\end{table*}

\providecommand{\multiple}[1]{\textcolor{gray}{#1}}
\begin{table*}[t]
\centering
\small
\setlength{\tabcolsep}{3.2pt}
\begin{tabular}{lccccccccccccc}
\toprule
Cyrillic & 0 & 1 & 2 & 3 & 4 & 5 & 6 & 7 & 8 & 9 & 10 & 11 & 12 \\
\midrule
\multicolumn{14}{l}{\textit{original}} \\
\addlinespace[2pt]
\foreignlanguage{russian}{б} (b) & \multiple{\textit{č}/\textit{č}/\textit{o}} & \checkmark & \checkmark & \checkmark & \checkmark & \checkmark & \checkmark & \checkmark & \checkmark & \checkmark & \checkmark & \checkmark & \checkmark \\
\foreignlanguage{russian}{в} (v) & \textit{s} & \checkmark & \checkmark & \checkmark & \checkmark & \checkmark & \checkmark & \checkmark & \checkmark & \checkmark & \checkmark & \checkmark & \checkmark \\
\foreignlanguage{russian}{г} (g/h) & \textit{r} & \textit{r} & \multiple{\textit{r}/\textit{r}/\checkmark} & \multiple{\checkmark/\checkmark/\textit{r}} & \checkmark & \checkmark & \checkmark & \checkmark & \checkmark & \checkmark & \checkmark & \checkmark & \checkmark \\
\foreignlanguage{russian}{д} (d) & \multiple{\textit{q}/\textit{q}/\checkmark} & \checkmark & \checkmark & \checkmark & \checkmark & \checkmark & \checkmark & \checkmark & \checkmark & \checkmark & \checkmark & \checkmark & \checkmark \\
\foreignlanguage{russian}{ж} (ž/z/j) & \textit{x} & \textit{x} & \textit{x} & \textit{x} & \textit{x} & \multiple{\checkmark/\checkmark/\textit{x}} & \checkmark & \checkmark & \checkmark & \checkmark & \checkmark & \checkmark & \checkmark \\
\foreignlanguage{russian}{и} (i/y) & \textit{u} & \checkmark & \checkmark & \checkmark & \checkmark & \checkmark & \checkmark & \checkmark & \checkmark & \checkmark & \checkmark & \checkmark & \checkmark \\
\foreignlanguage{russian}{л} (l) & \textit{n} & \multiple{\textit{n}/\textit{n}/\textit{h}} & \textit{n} & \multiple{\checkmark/\checkmark/\textit{n}} & \checkmark & \checkmark & \checkmark & \checkmark & \checkmark & \checkmark & \checkmark & \checkmark & \checkmark \\
\foreignlanguage{russian}{п} (p) & \textit{n} & \textit{n} & \multiple{\textit{n}/\textit{n}/\checkmark} & \multiple{\textit{n}/\textit{n}/\checkmark} & \multiple{\checkmark/\checkmark/\textit{n}} & \multiple{\checkmark/\checkmark/\textit{n}} & \multiple{\checkmark/\checkmark/\textit{n}} & \multiple{\checkmark/\checkmark/\textit{n}} & \checkmark & \checkmark & \checkmark & \checkmark & \checkmark \\
\foreignlanguage{russian}{р} (r) & \textit{p} & \textit{p} & \textit{p} & \textit{p} & \textit{p} & \textit{p} & \textit{p} & \textit{p} & \multiple{\textit{p}/\textit{p}/\checkmark} & \multiple{\textit{p}/\textit{p}/\checkmark} & \multiple{\checkmark/\checkmark/\textit{p}} & \multiple{\checkmark/\checkmark/\textit{p}} & \checkmark \\
\foreignlanguage{russian}{с} (s) & \textit{c} & \textit{c} & \textit{c} & \textit{c} & \multiple{\checkmark/\checkmark/\textit{c}} & \multiple{\checkmark/\checkmark/\textit{c}} & \checkmark & \checkmark & \checkmark & \checkmark & \checkmark & \checkmark & \checkmark \\
\foreignlanguage{russian}{у} (u) & \textit{y} & \textit{y} & \textit{y} & \checkmark & \checkmark & \checkmark & \checkmark & \checkmark & \checkmark & \checkmark & \checkmark & \checkmark & \checkmark \\
\foreignlanguage{russian}{ф} (f) & \textit{g} & \multiple{\textit{đ}/\textit{đ}/\textit{w}} & \multiple{\textit{đ}/\textit{đ}/\textit{w}} & \multiple{\textit{đ}/\textit{đ}/\checkmark} & \multiple{\textit{đ}/\textit{đ}/\checkmark} & \multiple{\textit{đ}/\textit{đ}/\checkmark} & \multiple{\checkmark/\checkmark/\textit{đ}} & \multiple{\checkmark/\checkmark/\textit{đ}} & \checkmark & \checkmark & \checkmark & \checkmark & \checkmark \\
\foreignlanguage{russian}{ц} (c) & \textit{u} & \multiple{\textit{q}/\textit{q}/\textit{u}} & \textit{q} & \multiple{\textit{q}/\textit{q}/\checkmark} & \multiple{\textit{q}/\textit{q}/\checkmark} & \multiple{\textit{q}/\textit{q}/\checkmark} & \checkmark & \checkmark & \checkmark & \checkmark & \checkmark & \checkmark & \checkmark \\
\foreignlanguage{russian}{ґ} (g) & \textit{r} & \textit{r} & \multiple{\checkmark/\checkmark/\textit{đ}} & \checkmark & \multiple{\checkmark/\checkmark/\textit{đ}} & \checkmark & \checkmark & \checkmark & \checkmark & \checkmark & \checkmark & \checkmark & \checkmark \\
\foreignlanguage{russian}{й} (j) & \multiple{\textit{ž}/\textit{ž}/\textit{n}} & \textit{ž} & \multiple{\checkmark/\checkmark/\textit{ž}} & \checkmark & \checkmark & \checkmark & \checkmark & \checkmark & \checkmark & \checkmark & \checkmark & \checkmark & \multiple{\checkmark/\checkmark/\textit{i}} \\
\foreignlanguage{russian}{ы} (y) & \textit{i} & \textit{i} & \textit{i} & \textit{i} & \textit{i} & \textit{i} & \multiple{\textit{i}/\textit{i}/\checkmark} & \multiple{\textit{i}/\textit{i}/\checkmark} & \multiple{\textit{i}/\textit{i}/\checkmark} & \multiple{\textit{i}/\textit{i}/\textit{a}} & \multiple{\textit{i}/\textit{i}/\checkmark} & \multiple{\textit{i}/\textit{i}/\textit{u}} & \multiple{\textit{i}/\textit{i}/\textit{u}} \\
\foreignlanguage{russian}{э} (e) & \textit{a} & \textit{a} & \multiple{\checkmark/\checkmark/\textit{a}} & \multiple{\checkmark/\checkmark/\textit{a}} & \checkmark & \checkmark & \checkmark & \checkmark & \checkmark & \checkmark & \checkmark & \checkmark & \checkmark \\
\foreignlanguage{russian}{ч} (č/c) & \textit{u} & \textit{u} & \multiple{\textit{h}/\textit{u}/\textit{n}} & \multiple{\textit{n}/\textit{v}/\checkmark} & \checkmark & \checkmark & \checkmark & \checkmark & \checkmark & \checkmark & \checkmark & \checkmark & \checkmark \\
\foreignlanguage{russian}{ш} (š/s) & \textit{u} & \textit{m} & \textit{m} & \multiple{\checkmark/\checkmark/\textit{m}} & \checkmark & \checkmark & \checkmark & \checkmark & \checkmark & \checkmark & \checkmark & \checkmark & \checkmark \\
\foreignlanguage{russian}{ћ} (ć/c) & \textit{h} & \textit{h} & \multiple{\checkmark/\checkmark/\textit{h}} & \checkmark & \checkmark & \checkmark & \checkmark & \checkmark & \checkmark & \checkmark & \checkmark & \checkmark & \checkmark \\
\foreignlanguage{russian}{ђ} (đ/d) & \textit{h} & \multiple{\textit{h}/\textit{h}/\checkmark} & \checkmark & \checkmark & \checkmark & \checkmark & \checkmark & \checkmark & \checkmark & \checkmark & \checkmark & \checkmark & \checkmark \\
\addlinespace[2pt]
matched & 11.3 & 15.3 & 19.3 & 24 & 26.7 & 27.7 & 29.7 & 29.7 & 30.7 & 30.3 & 31 & 30.7 & 30.7 \\
\midrule
\multicolumn{14}{l}{\textit{+translit}} \\
\addlinespace[2pt]
\foreignlanguage{russian}{б} (b) & \textit{o} & \checkmark & \checkmark & \checkmark & \checkmark & \checkmark & \checkmark & \checkmark & \checkmark & \checkmark & \checkmark & \checkmark & \checkmark \\
\foreignlanguage{russian}{в} (v) & \textit{s} & \checkmark & \checkmark & \checkmark & \checkmark & \checkmark & \checkmark & \checkmark & \checkmark & \checkmark & \checkmark & \checkmark & \checkmark \\
\foreignlanguage{russian}{г} (g/h) & \textit{r} & \textit{r} & \checkmark & \checkmark & \checkmark & \checkmark & \checkmark & \checkmark & \checkmark & \checkmark & \checkmark & \checkmark & \checkmark \\
\foreignlanguage{russian}{ж} (ž/z/j) & \textit{x} & \textit{x} & \checkmark & \checkmark & \checkmark & \checkmark & \checkmark & \checkmark & \checkmark & \checkmark & \checkmark & \checkmark & \checkmark \\
\foreignlanguage{russian}{и} (i/y) & \textit{u} & \checkmark & \checkmark & \checkmark & \checkmark & \checkmark & \checkmark & \checkmark & \checkmark & \checkmark & \checkmark & \checkmark & \checkmark \\
\foreignlanguage{russian}{л} (l) & \multiple{\textit{x}/\textit{x}/\textit{n}} & \multiple{\textit{h}/\textit{h}/\textit{n}} & \checkmark & \checkmark & \checkmark & \checkmark & \checkmark & \checkmark & \checkmark & \checkmark & \checkmark & \checkmark & \checkmark \\
\foreignlanguage{russian}{п} (p) & \textit{n} & \multiple{\textit{n}/\textit{n}/\checkmark} & \checkmark & \checkmark & \checkmark & \checkmark & \checkmark & \checkmark & \checkmark & \checkmark & \checkmark & \checkmark & \checkmark \\
\foreignlanguage{russian}{р} (r) & \textit{p} & \textit{p} & \textit{p} & \multiple{\textit{p}/\textit{p}/\checkmark} & \checkmark & \checkmark & \checkmark & \checkmark & \checkmark & \checkmark & \checkmark & \checkmark & \checkmark \\
\foreignlanguage{russian}{с} (s) & \textit{c} & \textit{c} & \multiple{\checkmark/\checkmark/\textit{c}} & \checkmark & \checkmark & \checkmark & \checkmark & \checkmark & \checkmark & \checkmark & \checkmark & \checkmark & \checkmark \\
\foreignlanguage{russian}{у} (u) & \textit{y} & \textit{y} & \checkmark & \checkmark & \checkmark & \checkmark & \checkmark & \checkmark & \checkmark & \checkmark & \checkmark & \checkmark & \checkmark \\
\foreignlanguage{russian}{ф} (f) & \textit{g} & \multiple{\textit{đ}/\textit{đ}/\textit{w}} & \checkmark & \checkmark & \checkmark & \checkmark & \checkmark & \checkmark & \checkmark & \checkmark & \checkmark & \checkmark & \checkmark \\
\foreignlanguage{russian}{ц} (c) & \textit{u} & \multiple{\textit{q}/\textit{q}/\textit{u}} & \checkmark & \checkmark & \checkmark & \checkmark & \checkmark & \checkmark & \checkmark & \checkmark & \checkmark & \checkmark & \checkmark \\
\foreignlanguage{russian}{ґ} (g) & \textit{r} & \multiple{\textit{č}/\textit{f}/\checkmark} & \checkmark & \checkmark & \checkmark & \checkmark & \checkmark & \checkmark & \checkmark & \checkmark & \checkmark & \checkmark & \checkmark \\
\foreignlanguage{russian}{й} (j) & \multiple{\textit{ž}/\textit{ž}/\textit{n}} & \checkmark & \checkmark & \checkmark & \checkmark & \checkmark & \checkmark & \checkmark & \checkmark & \checkmark & \checkmark & \checkmark & \checkmark \\
\foreignlanguage{russian}{ы} (y) & \textit{i} & \multiple{\textit{u}/\textit{u}/\textit{i}} & \checkmark & \checkmark & \checkmark & \checkmark & \checkmark & \checkmark & \checkmark & \checkmark & \checkmark & \checkmark & \checkmark \\
\foreignlanguage{russian}{э} (e) & \textit{a} & \multiple{\checkmark/\checkmark/\textit{a}} & \checkmark & \checkmark & \checkmark & \checkmark & \checkmark & \checkmark & \checkmark & \checkmark & \checkmark & \checkmark & \checkmark \\
\foreignlanguage{russian}{ч} (č/c) & \textit{u} & \multiple{\textit{u}/\textit{u}/\checkmark} & \checkmark & \checkmark & \checkmark & \checkmark & \checkmark & \checkmark & \checkmark & \checkmark & \checkmark & \checkmark & \checkmark \\
\foreignlanguage{russian}{ш} (š/s) & \textit{u} & \multiple{\textit{m}/\textit{m}/\checkmark} & \checkmark & \checkmark & \checkmark & \checkmark & \checkmark & \checkmark & \checkmark & \checkmark & \checkmark & \checkmark & \checkmark \\
\foreignlanguage{russian}{ћ} (ć/c) & \textit{h} & \multiple{\textit{h}/\textit{h}/\checkmark} & \checkmark & \checkmark & \checkmark & \checkmark & \checkmark & \checkmark & \checkmark & \checkmark & \checkmark & \checkmark & \checkmark \\
\foreignlanguage{russian}{ђ} (đ/d) & \textit{h} & \checkmark & \checkmark & \checkmark & \checkmark & \checkmark & \checkmark & \checkmark & \checkmark & \checkmark & \checkmark & \checkmark & \checkmark \\
\addlinespace[2pt]
matched & 12 & 19.3 & 30.7 & 31.3 & 32 & 32 & 32 & 32 & 32 & 32 & 32 & 32 & 32 \\
\bottomrule
\end{tabular}
\caption{PIXEL: nearest Latin letter of each Cyrillic letter per layer, in context. \checkmark: the nearest Latin letter is the transliteration; letters separated by / (grey): the 3 seeds disagree. Matched: mean number of the 32 letters whose nearest Latin letter is a transliteration. Letters matched at every layer and seed are omitted. }
\label{tab:PIXEL-letter-mismatches_context}
\end{table*}


\end{document}